\documentclass[runningheads]{llncs}
\usepackage[T1]{fontenc}
\usepackage{newtxtext}
\usepackage[varvw]{newtxmath}
\usepackage{graphicx}
\usepackage{url}
\usepackage{booktabs}
\usepackage{multirow}
\newcommand{\hit}[1]{\makebox[1.3cm]{\textbf{#1}}}
\newcommand{\miss}[1]{\makebox[1.3cm]{#1}}

\begin{document}
\title{Generative vs. Embedding-Based Emotion Recognition in Dialogue: The Role of Symbolic Multimodal Cues}
\titlerunning{Analysing Audio-Visual Cues for ERC}
\author{Prajwal Vijay Kajare\inst{1} \and
Vivek Sapkal\inst{1} \and
Priyanshu Priya\inst{2} \and
Bikash Santra\inst{1} \and
Asif Ekbal\inst{3}}

\authorrunning{P. V. Kajare et al.}

\institute{Indian Institute of Technology Jodhpur, Jodhpur, India \and
University of Caen Normandy, Caen, France \and
Indian Institute of Technology Patna, Patna, India}
\maketitle

\begin{abstract}
Emotion recognition in conversation (ERC) requires inferring affect that is often implicit, context-dependent, and unevenly distributed across classes. Large language model (LLM) approaches enrich transcripts with history, emotion interpretations, and retrieved demonstrations, but it remains unclear whether voice and face still help once text is enriched. We study this question on IEMOCAP and MELD under two formulations. In the generative setting, we add verbalised facial Action Units and prosodic descriptors to a strong LLM pipeline and test focal loss. In the discriminative setting, we propose ProCL, a parameter-efficient Prototype-guided Contrastive Learning framework combining Qwen3-Embedding-8B, low-rank adaptation, a class-balanced memory bank, supervised contrastive learning, and multiple HDBSCAN prototypes per emotion. Experiments show that context is the dominant signal and that multimodal gains depend on the formulation: visual cues help IEMOCAP generation most, whereas audio cues are more reliable for ProCL. ProCL achieves 70.98 accuracy and 70.85 weighted F1 on IEMOCAP, outperforming five discriminative baselines while training only 15M parameters, 17.2\% of the 87.29M used by the generative reference.
\keywords{Emotion recognition in conversation \and Multimodal learning \and Contrastive learning \and Prototype learning \and Parameter-efficient fine-tuning}
\end{abstract}

\section{Introduction}

Emotion Recognition in Conversation (ERC) assigns an emotion label to each utterance in a multi-turn dialogue. The same sentence can sound warm, tired, sarcastic, or angry, so dialogue context, prosody, and facial expression all help resolve its meaning, and multimodal ERC models have used these signals~\cite{hu2021mmgcn,shen2021directed,nguyen2024curriculum}. Recent large language model (LLM) approaches instead enrich the text: PRC-Emo~\cite{li2026llms} adds generated speaker characteristics, explicit and implicit emotion interpretations, retrieved demonstrations, and an emotional-shift curriculum. This raises a practical question: do voice and face still help once the transcript is enriched, and does the answer differ between a generative model that predicts a label from a prompt and a discriminative model that separates classes in an embedding space? A second challenge is separating emotions that differ mainly in intensity, especially rare ones. Supervised contrastive learning~\cite{khosla2020supervised} and prototypical methods~\cite{song2022supervised} organise class structure, but a single prototype may not capture the varied ways an emotion is expressed, and both objectives need an adaptable encoder.

We study these questions on IEMOCAP and MELD. First, we extend a reproduced PRC-Emo pipeline with verbalised facial Action Units from OpenFace~\cite{baltruvsaitis2016openface} and prosodic descriptions from OpenSMILE~\cite{eyben2015geneva}, and test focal loss~\cite{lin2017focal} as a class-imbalance explanation on MELD. Second, we introduce Prototype-guided Contrastive Learning (ProCL), a discriminative framework on Qwen3-Embedding-8B~\cite{zhang2025qwen3} that combines low-rank adaptation, supervised contrastive learning, a class-balanced memory bank, and multiple HDBSCAN-derived prototypes per emotion~\cite{campello2013density}; adaptation lets the losses reshape the embeddings, while multiple prototypes preserve distinct patterns within a class. Context remains the strongest signal, visual descriptions help generation on IEMOCAP, audio helps ProCL most, and combining both does not consistently help. ProCL reaches 70.85 weighted F1 on IEMOCAP with 15 million trainable parameters, against 87.29 million for the generative reference, but trails the strongest discriminative baseline on MELD. In summary, our contributions are:
\begin{itemize}
    \item ProCL, a parameter-efficient framework combining encoder adaptation, contrastive learning, a class-balanced memory bank, and multiple emotion prototypes, with an analysis of how these components interact.
    \item A verbalised audio-visual extension of a PRC-Emo-style generative pipeline, with a focal-loss test of the class-imbalance explanation.
    \item A comparison of modality inputs across both formulations, with ablations and a qualitative and error analysis of when voice and face help.
\end{itemize}

\section{Related Work}

Early ERC models capture conversational structure explicitly: DialogueRNN~\cite{majumder2019dialoguernn} tracks recurrent speaker states, DialogueGCN~\cite{ghosal2019dialoguegcn} uses utterance graphs, DAG-ERC~\cite{shen2021directed} models long-range dependencies with a directed acyclic graph, COSMIC~\cite{ghosal2020cosmic} adds commonsense knowledge, and BERT-ERC~\cite{qin2023bert} fine-tunes a guided text encoder; all rely on text alone and miss affect carried by tone or facial expression. LLM-based work recasts ERC as instruction-guided generation. InstructERC~\cite{lei2023instructerc} follows instructions, and BiosERC~\cite{xue2024bioserc} adds generated speaker biographies before low-rank fine-tuning~\cite{hu2021lora}. PRC-Emo~\cite{li2026llms} combines speaker characteristics, explicit and implicit emotion interpretations, retrieved in-context demonstrations, and a curriculum extending emotional-shift modelling~\cite{nguyen2024curriculum} to within- and cross-speaker transitions. Multimodal ERC recovers affect absent from transcripts by fusing continuous modality features: MMGCN~\cite{hu2021mmgcn} uses multimodal graphs, MultiDAG+CL~\cite{nguyen2024curriculum} combines directed-graph fusion with curriculum learning, CBERL~\cite{meng2024deep} addresses class imbalance, DER-GCN~\cite{ai2024gcn} models dialogue and event relations, and LSDGNN+ICL~\cite{li2025long} adds speaker dynamics. For class separation, supervised contrastive learning~\cite{khosla2020supervised} increases within-class agreement, and SACL-LSTM~\cite{hu2023supervised} and SPCL-CL-ERC~\cite{song2022supervised} apply contrastive or prototypical objectives to ERC; we extend this with several prototypes per emotion. Unlike these fusion networks, whose dense features an LLM cannot read, we inject symbolic facial and prosodic descriptions into the prompt and organise the embedding space directly.

\section{Methodology}
\label{sec:method}

\begin{figure}[!t]
\centering
\includegraphics[width=0.99\textwidth]{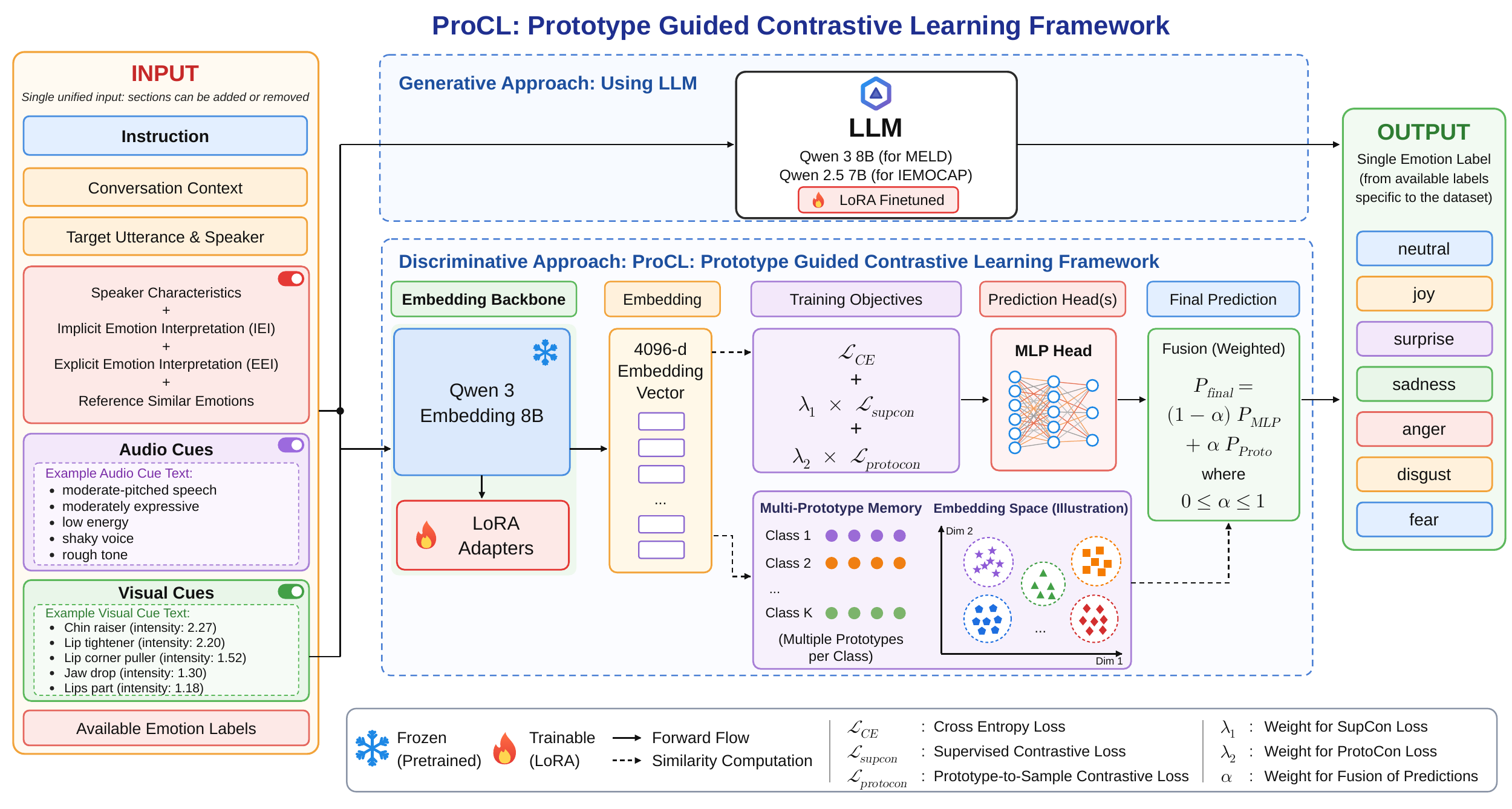}
\Description{A flow diagram of the enhanced generative prompt. It shows the inherited PRC-Emo evidence, the added audio and visual cue blocks, dataset-specific Qwen classifiers, and the OpenSMILE and OpenFace pipelines used to verbalise the two modalities.}
\caption{Overview. A PRC-Emo-style prompt~\cite{li2026llms} gains verbalised audio (OpenSMILE) and visual (OpenFace AU) cues. \textbf{Top:} a LoRA-tuned LLM (Qwen3-8B for MELD, Qwen2.5-7B for IEMOCAP) generates the label. \textbf{Bottom:} ProCL fuses MLP and prototype predictions via a gate $\alpha$.}
\label{fig:methodology}
\end{figure}

Our method extends PRC-Emo~\cite{li2026llms}, which combines prompt-generated emotion knowledge, retrieved demonstrations, and easy-to-hard LoRA~\cite{hu2021lora} training. Both routes in Fig.~\ref{fig:methodology} share one prompt, extended with symbolic voice~\cite{eyben2015geneva} and face~\cite{baltruvsaitis2016openface} descriptions. The generative route (top) tests whether these cues still help once the text is enriched. Because label-token likelihood does not organise class geometry, ProCL (bottom) replaces generation with embedding classification using Qwen3-Embedding-8B~\cite{zhang2025qwen3}, supervised contrastive learning~\cite{khosla2020supervised}, and multiple HDBSCAN~\cite{campello2013density} prototypes per emotion, so that distinct behaviours within a class, such as shouted and suppressed anger, stay separate.

\subsection{Shared Task and PRC-Emo Reference}

Each utterance $u_i$ has speaker $s_i$, label $y_i\in\mathcal{Y}$, five-turn context $C_i$, and, when available, audio $a_i$ and video $v_i$. In PRC-Emo, Qwen3-14B generates a speaker description $b_i$ and explicit and implicit interpretations $(e_i,m_i)$, and a LoRA-adapted model predicts the label from $x_i=T(C_i,u_i,b_i,e_i,m_i,R_i,\mathcal{Y})$, where Sentence-BERT retrieves three demonstrations $R_i$ from a 36,712-utterance repository (IEMOCAP, MELD, EmoryNLP, and 14,009 GPT-4o-generated, human-verified utterances). Its curriculum ranks conversations by arousal-valence-weighted shifts within and across speakers (two buckets, four epochs); all of this stays fixed while modalities vary. To test whether MELD's neutral imbalance alone limits generation, we replace the generative cross-entropy with focal loss~\cite{lin2017focal}, $\mathcal{L}_{\mathrm{FL}}=-n^{-1}\sum_i\omega_{y_i}(1-p_i[y_i])^{\gamma}\log p_i[y_i]$, where $p_i[y_i]$ is the gold-label-token probability, $\gamma$ suppresses easy examples, and $\omega_{y_i}$ is an optional class weight.

\subsection{Symbolic Multimodal Prompt Evidence}
\label{sec:symbolic}

Each non-textual channel becomes a deterministic prompt block inserted after the context and used by both routes; all inherited sections stay unchanged. For video, OpenFace returns the intensity $\alpha_f[k]$ of Action Unit (AU) $k$ in frame $f$; we take $f^*=\arg\max_f\sum_k\alpha_f[k]$, keep units with $\alpha_{f^*}[k]\geq0.8$, and name them by intensity (e.g., ``Chin raiser (2.27), lip tightener (2.20)''), or state that no salient expression was detected. For audio, six eGeMAPSv02 summaries from OpenSMILE (mean pitch, pitch variability, loudness, jitter, shimmer, and spectral flux) are binned at the 33rd and 66th percentiles into phrases (e.g., ``moderate pitch, low energy, a shaky voice, rough tone''). The system preamble defines the two blocks, the closing instruction asks for the label ``based on the conversation, visual and audio cues, retrieved examples, emotion interpretations, and speaker characteristics'', and a fallback covers missing cues.

\subsection{ProCL: Prototype-Guided Contrastive Learning}
\label{sec:embedding_method}

ProCL couples multiple class prototypes, which define where each emotion should lie, with LoRA adaptation, which lets the encoder move embeddings toward them; neither suffices alone. ProCL encodes an instruction-formatted input $\bar{x}_i$ (target, context, cues) as $z_i=E_\phi(\bar{x}_i)/\lVert E_\phi(\bar{x}_i)\rVert_2\in\mathbb{R}^{4096}$; a two-layer EmotionMLP gives logits $\ell_i=g_\theta(z_i)$ and probabilities $\pi_i=\mathrm{softmax}(\ell_i)$. Since cross-entropy does not organise the embedding geometry, we add supervised contrastive learning~\cite{khosla2020supervised} with positives $\mathcal{P}(i)=\{p\in\mathcal{B}\setminus\{i\}:y_p=y_i\}$ in batch $\mathcal{B}$:
\begin{equation}
\mathcal{L}_{\mathrm{SC}}(i)
=-\frac{1}{|\mathcal{P}(i)|}\sum_{p\in\mathcal{P}(i)}
\log\frac{e^{z_i^\top z_p/\tau}}
{\sum_{a\in\mathcal{B}\setminus\{i\}}e^{z_i^\top z_a/\tau}}.
\label{eq:supcon}
\end{equation}
A balanced pair sampler helps rare classes contribute pairs, and one bounded queue $\mathcal{M}_c$ per class supplies the $k$ nearest same-class entries $\mathcal{P}_k(i)$ and $m$ nearest other-class entries $\mathcal{N}_m(i)$:
\begin{equation}
\mathcal{L}_{\mathrm{MB}}(i)
=-\frac{1}{k}\sum_{p\in\mathcal{P}_k(i)}
\log\frac{e^{z_i^\top z_p/\tau}}
{\sum_{a\in\mathcal{P}_k(i)\cup\mathcal{N}_m(i)}e^{z_i^\top z_a/\tau}}.
\label{eq:memory}
\end{equation}
$\mathcal{L}_{\mathrm{SupCon}}$ averages $\mathcal{L}_{\mathrm{SC}}$, or $\mathcal{L}_{\mathrm{MB}}$ with the bank, over anchors with a positive. Both losses act on $z_i$, so they reshape the space only if the encoder is trainable.

We project embeddings to $\widetilde z_i=W_{\mathrm{PCA}}z_i\in\mathbb{R}^{50}$, cluster each class with HDBSCAN, and use cluster means as prototypes $p_c^t$; noise points join their class's nearest prototype, degenerate classes use one centroid, and prototypes are rebuilt every epoch after a one-epoch warm-up. The rebuild links prototypes to adaptation: LoRA moves embeddings toward their prototypes, and the next rebuild re-clusters the moved embeddings, whereas a frozen encoder would recover the same clusters every epoch. With $s_{i,c,t}=\cos(\widetilde z_i,p_c^t)$, class evidence is $q_i[c]=\log\sum_t\exp(s_{i,c,t}/\tau_p)$, $\tau_p=0.07$, and the nearest gold prototype $t_i^+=\arg\max_t s_{i,y_i,t}$ is the positive against all other-class prototypes:
\begin{equation}
\mathcal{L}_{\mathrm{ProtoCon}}
=-\frac{1}{n}\sum_{i=1}^{n}\log
\frac{e^{s_{i,y_i,t_i^+}/\tau_p}}
{e^{s_{i,y_i,t_i^+}/\tau_p}+\sum_{c\ne y_i}\sum_{t=1}^{K_c}e^{s_{i,c,t}/\tau_p}}.
\label{eq:proto_loss}
\end{equation}
The prediction fuses both branches with a learned gate $\alpha=\sigma(a)$, and the objective adds the auxiliary losses ($\lambda_1=0.3$, $\lambda_2=0.1$):
\begin{equation}
\hat P_i=\alpha\,\pi_i+(1-\alpha)\,\mathrm{softmax}(q_i),\quad
\mathcal{L}=\mathcal{L}_{\mathrm{CE}}+\lambda_1\mathcal{L}_{\mathrm{SupCon}}+\lambda_2\mathcal{L}_{\mathrm{ProtoCon}},
\label{eq:fusion}
\end{equation}
where $\mathcal{L}_{\mathrm{CE}}=-n^{-1}\sum_i\log\hat P_i[y_i]$. LoRA adapters on the $q$, $k$, $v$, and $o$ projections give $\mathcal{L}_{\mathrm{SupCon}}$ and $\mathcal{L}_{\mathrm{ProtoCon}}$ a path into the encoder and raise trainable parameters from 4.46M (frozen encoder with EmotionMLP) to 15M, versus 87.29M for the generative reference; prototypes add no trainable weights.

\section{Experiments}
\label{sec:experiments}
\noindent \textbf{Datasets.}
IEMOCAP~\cite{busso2008iemocap} contains 151 scripted and improvised dyadic conversations by actors with six labels and clear vocal and facial displays. MELD~\cite{poria2019meld} contains 1,433 multi-party \emph{Friends} conversations with seven labels; humour, sarcasm, speaker changes, scene cuts, and neutral imbalance make it harder. Train (including validation) and test splits hold 5,810 and 1,623 utterances (120 and 31 dialogues) for IEMOCAP, and 11,098 and 2,610 utterances (1,152 and 280 dialogues) for MELD.

\noindent \textbf{Baselines.}
Generative baselines are MSE-Adapter~\cite{yang2025mse}, CoG-BART~\cite{li2022contrast}, InstructERC~\cite{lei2023instructerc}, BiosERC~\cite{xue2024bioserc}, and PRC-Emo~\cite{li2026llms}; discriminative baselines are DAG-ERC~\cite{shen2021directed}, EmoBERTa~\cite{kim2021emoberta}, SACL-LSTM~\cite{hu2023supervised}, CBERL~\cite{meng2024deep}, and SPCL-CL-ERC~\cite{song2022supervised}, spanning adapters, instruction tuning, graph context, pretrained encoders, imbalance-aware learning, and contrastive or prototypical objectives. Parameter efficiency is compared with MSE-Adapter and PRC-Emo.


\noindent \textbf{Implementation Details.}
Generative training uses four epochs, a linear schedule, learning rate $3\times10^{-4}$, batch size one with four accumulation steps, gradient norm $0.3$, and warm-up $0.03$, easier conversations first; retrieval uses the Sentence-BERT model all-MiniLM-L6-v2 with flat FAISS. Hyperparameters (context, AU threshold, audio bins, LoRA rank, optimisation, $\lambda$, $\tau_p$, PCA size) were tuned on validation weighted F1 (W-F1); test data serve only final evaluation. All reported results use random seed 42.

\section{Results and Analysis}
\label{sec:results}

\subsection{Overall Performance}

In Table~\ref{tab:generative}, our text-only models are within 1.26 (IEMOCAP) and 0.89 (MELD) W-F1 of reported PRC-Emo. On IEMOCAP, audio cues reach 72.19 W-F1 and visual cues 72.80, above PRC-Emo (71.95) and the 13B InstructERC and BiosERC, so facial evidence disambiguates enriched text. On MELD, the audio and visual variants (68.44, 69.10) fall below text-only (69.55), and focal loss lowers it to 68.99, so imbalance is not the only limitation.

\begin{table}[!t]
\centering
\caption{Generative ERC results (MELD text-only: matched Qwen3, cross entropy)}
\label{tab:generative}
\scriptsize
\setlength{\tabcolsep}{4pt}
\begin{tabular}{@{}llcccc@{}}
\toprule
\multirow{2}{*}{Method} & \multirow{2}{*}{Backbone or setting} & \multicolumn{2}{c}{IEMOCAP} & \multicolumn{2}{c}{MELD} \\
\cmidrule(lr){3-4}\cmidrule(lr){5-6}
 & & Acc. & W-F1 & Acc. & W-F1 \\
\midrule
MSE-Adapter~\cite{yang2025mse} & ChatGLM3-6B, 2.63M adapter & -- & -- & 66.23 & 65.13 \\
CoG-BART~\cite{li2022contrast} & BART-large & 66.71 & 66.18 & 65.95 & 64.81 \\
InstructERC~\cite{lei2023instructerc} & LLaMA2-13B, LoRA & -- & 71.39 & -- & 69.15 \\
BiosERC~\cite{xue2024bioserc} & LLaMA2-13B, LoRA & -- & 71.19 & -- & 69.83 \\
PRC-Emo~\cite{li2026llms}, reported & Qwen2.5-7B / Qwen3-8B & 71.03 & 71.95 & \textbf{71.50} & \textbf{70.44} \\
\midrule
Ours (ProCL), reproduced text model & Qwen2.5-7B / Qwen3-8B & 70.55 & 70.69 & -- & -- \\
Ours (ProCL), audio descriptors & Generative prompt & 72.27 & 72.19 & 69.27 & 68.44 \\
Ours (ProCL), visual descriptors & Generative prompt & \textbf{72.70} & \textbf{72.80} & 70.28 & 69.10 \\
Matched Qwen3 baseline & Cross entropy & -- & -- & 70.50 & 69.55 \\
Matched Qwen3 diagnostic & Focal loss & -- & -- & 69.96 & 68.99 \\
\bottomrule
\end{tabular}
\end{table}

In Table~\ref{tab:embedding}, adapted ProCL reaches 70.85 W-F1 on IEMOCAP (+1.11 over SPCL-CL-ERC) and 70.98 accuracy (+1.62 over CBERL); with a frozen encoder, context raises W-F1 from 53.63 to 65.54. On MELD, ProCL trails SPCL-CL-ERC by 1.38 W-F1, and adaptation raises W-F1 over every frozen variant (65.87 vs.\ at most 64.41) but not accuracy, trading majority-class accuracy for minority recall.

\begin{table}[!t]
\centering
\caption{ProCL vs.\ discriminative systems (P: trainable parameters)}
\label{tab:embedding}
\scriptsize
\setlength{\tabcolsep}{4pt}
\begin{tabular}{@{}lccccc@{}}
\toprule
\multirow{2}{*}{Configuration} & \multirow{2}{*}{P} & \multicolumn{2}{c}{IEMOCAP} & \multicolumn{2}{c}{MELD} \\
\cmidrule(lr){3-4}\cmidrule(lr){5-6}
 & & Acc. & W-F1 & Acc. & W-F1 \\
\midrule
DAG-ERC~\cite{shen2021directed} & Full & 67.53 & 68.03 & 63.98 & 63.63 \\
EmoBERTa~\cite{kim2021emoberta} & Full & -- & 68.57 & -- & 65.61 \\
SACL-LSTM~\cite{hu2023supervised} & Full & -- & 69.22 & -- & 66.45 \\
CBERL~\cite{meng2024deep} & Full & 69.36 & 69.27 & \textbf{67.78} & 66.89 \\
SPCL-CL-ERC~\cite{song2022supervised} & Full & -- & 69.74 & -- & \textbf{67.25} \\
\midrule
ProCL: target, frozen & 4.46M & 54.41 & 53.63 & 66.59 & 64.41 \\
ProCL: context, frozen & 4.46M & 66.61 & 65.54 & 66.17 & 64.34 \\
ProCL: context + V, frozen & 4.46M & 65.68 & 64.60 & 65.59 & 63.99 \\
ProCL: context + A, frozen & 4.46M & 67.22 & 66.74 & 65.13 & 63.57 \\
ProCL: context + A/V, frozen & 4.46M & 67.34 & 66.73 & 64.79 & 63.23 \\
\midrule
ProCL: context + A, adapted + prototypes & 15M & \textbf{70.98} & \textbf{70.85} & 65.10 & 65.87 \\
\bottomrule
\end{tabular}
\end{table}

\begin{table}[!t]
\centering
\caption{Published multimodal and text systems (reported W-F1) vs.\ ours}
\label{tab:published_mm}
\scriptsize
\setlength{\tabcolsep}{4pt}
\begin{tabular}{@{}llcc@{}}
\toprule
System & Input and setting & IEMOCAP & MELD \\
\midrule
MMGCN~\cite{hu2021mmgcn} & T+A+V graph, continuous features & 66.22 & 58.65 \\
MultiDAG+CL~\cite{nguyen2024curriculum} & T+A+V directed acyclic graph, curriculum & 69.08 & 64.00 \\
DER-GCN~\cite{ai2024gcn} & T+A+V graph with event relations & 69.40 & 66.10 \\
GraphSmile~\cite{li2025tracing} & T+A+V graph, continuous features & \textbf{72.81} & 66.71 \\
BERT-ERC~\cite{qin2023bert}, best / student & Text only, past and future utterances & 71.70 / 70.84 & 67.11 / 66.65 \\
\midrule
ProCL (ours) & Context + audio, adapted + prototypes & 70.85 & 65.87 \\
ProCL (ours) & Context + A/V, adapted + prototypes & 70.57 & 63.03 \\
Generative (ours) & PRC-Emo pipeline + audio descriptors & 72.19 & 68.44 \\
Generative (ours) & PRC-Emo pipeline + A/V descriptors & 69.57 & \textbf{68.99} \\
\bottomrule
\end{tabular}
\end{table}

Against published continuous-feature systems (Table \ref{tab:published_mm}), our generative pipeline leads on MELD, while GraphSmile \cite{li2025tracing} leads on IEMOCAP.

\subsubsection{Parameter Efficiency.}
Adapted ProCL trains 15M parameters, 17.2\% of PRC-Emo's 87.29M ($5.8\times$ fewer), losing only 0.05 accuracy and 1.10 W-F1 on IEMOCAP; relative to frozen ProCL (4.46M), adaptation adds 10.54M parameters but 4.12 W-F1. On MELD, ProCL is 4.57 W-F1 below PRC-Emo and 0.74 above MSE-Adapter (2.63M), so efficiency is dataset-dependent.

\subsection{Input-Matched Comparison of the Two Pipelines}
\label{sec:inputswap}

\begin{table}[!t]
\centering
\caption{Input-swap control (W-F1, context + A/V cues)}
\label{tab:inputswap}
\scriptsize
\setlength{\tabcolsep}{6pt}
\begin{tabular}{@{}llcc@{}}
\toprule
Dataset & Input & ProCL (discriminative) & Generative (PRC-Emo) \\
\midrule
\multirow{2}{*}{IEMOCAP} & Reduced (context + cues) & \textbf{70.57} & 67.31 \\
 & Full PRC-Emo prompt & 69.78 & 69.57 \\
\midrule
\multirow{2}{*}{MELD} & Reduced (context + cues) & 63.03 & 68.29 \\
 & Full PRC-Emo prompt & 65.15 & \textbf{68.99} \\
\bottomrule
\end{tabular}
\end{table}

Table~\ref{tab:inputswap} gives both pipelines the same inputs: on IEMOCAP they are close once both read the full prompt, and ProCL needs no knowledge generation or retrieval, whereas generation leads on MELD under either input.

\subsection{Ablation Study}

In Table~\ref{tab:ablation}, prototypes add 0.77 W-F1 on IEMOCAP and LoRA adds 1.01, but together they add 3.84, since LoRA lets the prototype loss reshape the encoder and each refresh follows the moved embeddings; on MELD, the head-only model is strongest (63.23), as sparse minority classes limit adaptation and clustering. Context adds 13.27 (IEMOCAP) and 3.60 (MELD) W-F1 over the target alone and audio a further 1.91 and 1.87, making context + audio best on both, whereas visual cues hurt IEMOCAP, are neutral on MELD, and hurt when combined with audio. This reverses the generative finding: one ProCL vector favours the fixed six-slot audio template over the variable-length AU list, whereas generation attends to individual AU tokens.

\begin{table}[!t]
\centering
\caption{ProCL ablation over learning components and inputs}
\label{tab:ablation}
\scriptsize
\setlength{\tabcolsep}{4pt}
\begin{tabular}{@{}lccccc@{}}
\toprule
\multirow{2}{*}{Variant} & \multirow{2}{*}{Params} & \multicolumn{2}{c}{IEMOCAP} & \multicolumn{2}{c}{MELD} \\
\cmidrule(lr){3-4}\cmidrule(lr){5-6}
 & & Acc. & W-F1 & Acc. & W-F1 \\
\midrule
\multicolumn{6}{@{}l}{\textit{Learning components; input fixed to context + audio + visual}} \\
ProCL head only & 4.46M & 67.34 & 66.73 & \textbf{64.79} & \textbf{63.23} \\
ProCL + prototypes & 4.46M & 67.47 & 67.50 & 63.10 & 61.32 \\
ProCL + adaptation & 15M & 67.47 & 67.74 & 61.65 & 63.03 \\
ProCL + adaptation + prototypes & 15M & \textbf{70.55} & \textbf{70.57} & 61.26 & 63.03 \\
\midrule
\multicolumn{6}{@{}l}{\textit{Input composition; learning fixed to adaptation + prototypes + EmotionMLP}} \\
Target only & 15M & 55.45 & 55.67 & 58.16 & 60.40 \\
Context & 15M & 68.95 & 68.94 & 62.41 & 64.00 \\
Context + visual & 15M & 67.96 & 67.80 & 62.34 & 64.19 \\
Context + audio & 15M & \textbf{70.98} & \textbf{70.85} & \textbf{65.10} & \textbf{65.87} \\
Context + audio + visual & 15M & 70.55 & 70.57 & 61.26 & 63.03 \\
\bottomrule
\end{tabular}
\end{table}

Exact McNemar tests on paired test predictions confirm the interaction: on IEMOCAP, adaptation and prototypes are significant only together ($p=0.021$; adaptation alone $p=0.74$); context is significant on both datasets ($p\le0.002$), and on MELD no cue differs significantly from context.

\begin{table}[!t]
\begin{minipage}[t]{0.505\textwidth}
\centering
\caption{Component ablation on IEMOCAP (context + A/V)}
\label{tab:component}
\resizebox{\linewidth}{!}{\scriptsize\setlength{\tabcolsep}{2pt}\renewcommand{\arraystretch}{1.44}\begin{tabular}{@{}llccc@{}}
\toprule
Variant & Single change & Acc. & W-F1 & Macro-F1 \\
\midrule
Full ProCL & -- & 70.55 & 70.57 & -- \\
$-$ supervised contrastive loss & $\lambda_1=0$ & \textbf{72.15} & \textbf{72.20} & \textbf{71.13} \\
$-$ class-balanced memory bank & in-batch SupCon only & 66.91 & 66.55 & 65.75 \\
$-$ prototype contrastive loss & $\lambda_2=0$ & 70.61 & 70.35 & 69.01 \\
$-$ fusion (classifier only) & $\alpha=1$ & 66.85 & 67.19 & 66.47 \\
$-$ fusion (prototypes only) & $\alpha=0$ & 67.10 & 67.26 & 66.36 \\
\bottomrule
\end{tabular}}
\end{minipage}\hfill
\begin{minipage}[t]{0.475\textwidth}
\centering
\caption{Per-class F1, precision, and recall of ProCL (context + A/V)}
\label{tab:perclass}
\resizebox{\linewidth}{!}{\scriptsize\setlength{\tabcolsep}{2pt}\begin{tabular}{@{}lccccc@{\hspace{12pt}}lcccc@{}}
\toprule
\multicolumn{5}{@{}c}{IEMOCAP} & & \multicolumn{5}{c@{}}{MELD} \\
\cmidrule(r){1-5}\cmidrule(l){7-11}
Class & $n$ & F1 & Prec. & Rec. & & Class & $n$ & F1 & Prec. & Rec. \\
\midrule
Happy & 144 & 52.2 & 51.7 & 52.8 & & Neutral & 1256 & 76.3 & 83.1 & 70.6 \\
Sad & 245 & 82.4 & 77.4 & 88.2 & & Surprise & 281 & 59.0 & 54.2 & 64.8 \\
Neutral & 384 & 70.6 & 71.5 & 69.8 & & Fear & 50 & 16.9 & 14.7 & 20.0 \\
Angry & 170 & 68.6 & 57.9 & 84.1 & & Sadness & 208 & 44.9 & 37.8 & 55.3 \\
Excited & 299 & 76.7 & 78.1 & 75.3 & & Joy & 402 & 64.2 & 61.7 & 66.9 \\
Frustrated & 381 & 64.1 & 74.6 & 56.2 & & Disgust & 68 & 32.1 & 27.0 & 39.7 \\
 & & & & & & Anger & 345 & 51.9 & 56.0 & 48.4 \\
\bottomrule
\end{tabular}}
\end{minipage}
\end{table}

Removing one component at a time (Table~\ref{tab:component}) shows that fusion carries the model: classifier-only ($\alpha=1$) or prototype-only ($\alpha=0$) prediction costs 3.38 and 3.31 W-F1, and in-batch contrast without the memory bank costs 4.02 (all $p<0.001$), whereas removing $\mathcal{L}_{\mathrm{ProtoCon}}$ changes W-F1 by only $-$0.22, so the gain comes from prototype scoring rather than its loss. Removing supervised contrast raises W-F1 by 1.63 ($p=0.02$), which we cannot separate from run-to-run variance. Removing articulation AUs (AU10, AU25, AU26) lowers ProCL from 70.57 to 68.94 W-F1 and raises generation from 69.57 to 70.20.

\subsection{Per-Class Results}
\label{sec:perclass}

Table~\ref{tab:perclass} shows that weighted F1 hides the rare classes: Macro-F1 trails W-F1 by at most 1.76 points on IEMOCAP but by 13.05--15.23 on MELD, where fear and disgust remain unsolved.

\subsection{Representation Geometry}
\label{sec:geometry}

In the full 4096-d space, adaptation with prototypes raises the cosine test silhouette of $z_i$ from 0.0230 to 0.0492 on IEMOCAP and from $-$0.0096 to 0.0468 on MELD, alongside matched-input W-F1 changes of +3.84 and $-$0.20. t-SNE, PCA, and UMAP projections agree: adapted IEMOCAP shows an arousal--valence-like layout (angry and frustrated opposite excited and happy, sad apart, neutral between), whereas on MELD adaptation mainly organises the frequent neutral and joy classes. IEMOCAP transfers from train to test (0.0515 vs.\ 0.0492), whereas MELD drops from 0.0959 to 0.0468, so its W-F1 barely changes.


\subsection{Qualitative and Error Analysis}
\label{sec:qualitative}
\label{sec:error}

We compare ProCL trained on context alone and with audio (+A), visual (+V), or both (+A/V) cues. A \emph{win} is an utterance a channel fixes relative to context only, and a \emph{failure} one it breaks (Table~\ref{tab:qualitative}).

\begin{table}
\caption{ProCL predictions on MELD dialogue 1187 (+A, +V, +A/V: context plus audio, visual, or both descriptors, in italics; correct predictions in bold)}\label{tab:qualitative}
\setlength{\tabcolsep}{2pt}
\begin{tabular*}{\textwidth}{@{\extracolsep{\fill}}p{4.3cm}ccccc@{}}
\toprule
Utterance & Context & +A & +V & +A/V & Correct \\
\midrule
\raggedright $u_{2}$ \textit{Monica}: ``Yeah I can! And don't think I don't, because I do! I mean all the time, you betcha!''
  & \miss{anger} & \miss{anger} & \miss{anger} & \hit{joy} & A/V \\
\multicolumn{6}{@{}p{\textwidth}@{}}{\scriptsize\textit{A: high pitch, high energy, stable speech, shaky voice, slightly rough tone. V: AU26 2.81, AU17 2.71, AU23 2.63, AU4 2.50}} \\
\midrule
\raggedright $u_{3}$ \textit{Rachel}: ``Monica. You've, you've done it right?''
  & \miss{anger} & \hit{surprise} & \miss{anger} & \miss{sadness} & A \\
\multicolumn{6}{@{}p{\textwidth}@{}}{\scriptsize\textit{A: high pitch, highly expressive, low energy, shaky voice, rough tone. V: AU15 5.00, AU25 2.99, AU1 1.85, AU2 1.47}} \\
\midrule
\raggedright $u_{4}$ \textit{Monica}: ``Of course I have! What do you think, I'm some 30 year old virgin?''
  & \miss{disgust} & \miss{disgust} & \hit{anger} & \miss{joy} & V \\
\multicolumn{6}{@{}p{\textwidth}@{}}{\scriptsize\textit{A: high pitch, moderately expressive, high energy, stable voice, clear tone. V: AU7 3.49, AU6 2.63, AU25 2.14, AU26 1.81}} \\
\midrule
\raggedright $u_{7}$ \textit{Monica}: ``It's not like, I haven't any opportunities.''
  & \hit{anger} & \miss{neutral} & \miss{neutral} & \miss{neutral} & Context \\
\multicolumn{6}{@{}p{\textwidth}@{}}{\scriptsize\textit{A: moderate pitch, moderate energy, slightly unstable voice, slightly rough tone. V: AU26 2.67, AU25 1.67, AU15 0.88}} \\
\midrule
\raggedright $u_{10}$ \textit{Monica}: ``He's not perfect, but umm, I think maybe I should just get it over with.''
  & \hit{neutral} & \hit{neutral} & \miss{fear} & \hit{neutral} & all but V \\
\multicolumn{6}{@{}p{\textwidth}@{}}{\scriptsize\textit{A: low pitch, low energy, stable speech, slightly unstable voice, rough tone. V: AU26 1.35, AU25 1.25, AU45 1.09, AU17 0.85}} \\
\bottomrule
\end{tabular*}
\end{table}

\textbf{When Voice and Face Help.}
The channels settle a choice between two labels the transcript has already narrowed. On IEMOCAP, every channel has more wins than failures (audio 116/83, visual 114/83, audio--visual 120/81; sign test $p\le0.032$), and 87--89\% of changes involve six intensity pairs resolved well above chance (excited/happy 61--73\%, angry/frustrated 60--69\%); frustrated, defined by delivery more than wording, gains under every channel (+20 to +53). In Table~\ref{tab:qualitative}, shaky, expressive delivery lets +A recover surprise ($u_3$), tensed lids (AU7) let +V restore anger ($u_4$), and high energy with pressed lips (AU23) lets +A/V read a boastful protest as joy ($u_2$).

\textbf{When Voice and Face Add Noise.}
On MELD, audio has 30 more failures than wins, visual 20, and audio--visual breaks even (210/210). Its common pairs are resolved at or below chance (joy/neutral 35\%, neutral/surprise 33\%), so audio turns neutral into joy (41) and surprise (24); on IEMOCAP, losses fall on neutral and sad, labels defined by an absent signal. Accurate descriptors \emph{flatten} anger to neutral ($u_7$) or \emph{escalate} neutral to fear through a blink ($u_{10}$): in a sitcom with a laugh track, animated delivery is the norm, so arousal cues fire on ordinary banter. Fusion is not additive: a lip corner depressor (AU15) pulls +A/V to sadness in $u_3$, and combining channels repairs 29 IEMOCAP utterances but breaks 29 (MELD: 101 and 96). Voice and face thus help when delivery reflects affect and the choice is between neighbouring intensities, and add noise when expressive delivery is the production style or the label is defined by the absence of a signal.

\textbf{Where ProCL Outperforms the Baselines.}
\label{sec:vsbaselines}
Against the generative pipeline and SPCL-CL-ERC~\cite{song2022supervised} (our reproduction, used only for paired comparison), ProCL's advantage lies in \emph{confusable intensity pairs}: excited/happy and angry/frustrated on IEMOCAP; anger/disgust, joy/surprise, and fear/sadness on MELD. On IEMOCAP, ProCL leads generation by only 0.8 accuracy points overall but by 4.62 on these pairs ($p=0.0002$), and SPCL-CL-ERC by 3.6 overall but by 5.43 ($p=0.0001$); on MELD, it trails both overall yet leads both on these pairs (+1.78, +1.33).

\begin{table}[!t]
\caption{Examples where ProCL is right and a baseline wrong, by failure type (ProCL's prediction is the gold label; correct predictions in bold)}
\label{tab:qual_baselines}
\setlength{\tabcolsep}{2pt}
\scriptsize
\begin{tabular*}{\textwidth}{@{\extracolsep{\fill}}p{4.5cm}ccc@{}}
\toprule
Utterance & ProCL & Generative & SPCL-CL-ERC \\
\midrule
\multicolumn{4}{@{}l}{\textit{(a) Wrong side of an intensity pair}} \\
\raggedright \textsc{iem} \textit{William}: ``\ldots You think I have an abrasive vibe, whatever.'' & \hit{angry} & \miss{frustrated} & \miss{frustrated} \\
\raggedright \textsc{meld} \textit{Chandler}: ``Right!'' & \hit{surprise} & \miss{joy} & \miss{joy} \\
\multicolumn{4}{@{}l}{\textit{(b) Fall-back to neutral or a distant label}} \\
\raggedright \textsc{meld} \textit{Rachel}: ``No. A break from us.'' & \hit{sadness} & \miss{neutral} & \miss{anger} \\
\multicolumn{4}{@{}l}{\textit{(c) Wording taken at face value}} \\
\raggedright \textsc{meld} \textit{Rachel}: ``Ohh, well, this is just perfect!'' & \hit{anger} & \miss{joy} & \miss{joy} \\
\bottomrule
\end{tabular*}
\end{table}

Table~\ref{tab:qual_baselines} shows the baseline failures that ProCL avoids: (a)~the wrong side of an intensity pair, which several prototypes per class can separate; (b)~a fall-back to neutral on flat turns; and (c)~sarcasm taken at face value. The cost is neutral: ProCL trails generation on neutral gold utterances by 11.46 (IEMOCAP) and 15.65 (MELD) points, most of its MELD gap.

\section{Conclusion}

We extended PRC-Emo with symbolic facial and prosodic cues and a focal-loss diagnostic, and introduced ProCL. Context dominates (+13.27 W-F1 on IEMOCAP, +3.60 on MELD); visual descriptions suit IEMOCAP generation, audio suits ProCL (+1.91 and +1.87 over context), and focal loss does not help MELD. With 15M trainable parameters ($5.8\times$ fewer than PRC-Emo), ProCL reaches 70.98 accuracy and 70.85 W-F1 on IEMOCAP, 1.11 above the best discriminative system and within 0.05 accuracy and 1.10 W-F1 of PRC-Emo; on MELD it trails PRC-Emo by 4.57 and SPCL-CL-ERC by 1.38.

\section*{Limitations and Future Directions}
Evaluation covers two datasets, and symbolic descriptors may discard temporal detail. Future work will explore reliability-aware multimodal contrastive spaces, dialogue-phase curricula, and downstream tasks such as negotiation, where dialogue agents already model persona~\cite{priya2024trip}, politeness~\cite{priya2025genteel}, and personality-driven argumentation~\cite{priya2025we}, and select emotion-aware strategies~\cite{kajare2026prisma}; multimodal affect estimates could inform such strategy choices and concession timing.

\begin{credits}
\section*{\discintname}
The authors have no competing interests to declare that are relevant to the content of this article.
\end{credits}

\bibliographystyle{splncs04}
\bibliography{references}
\end{document}